\documentclass[letterpaper,journal]{IEEEtran}

\usepackage{amsmath,amsfonts,amssymb}
\usepackage{graphicx}
\usepackage{cite} 
\usepackage{url}
\usepackage{booktabs}
\usepackage{tabularx}
\usepackage{array}
\usepackage{multirow}
\usepackage{xcolor}
\usepackage{enumitem}
\usepackage[hidelinks]{hyperref}
\usepackage{orcidlink}
\usepackage{adjustbox}

\usepackage[table]{xcolor}

\setlist[itemize]{leftmargin=*,itemsep=1pt,topsep=2pt,parsep=0pt}
\setlist[enumerate]{leftmargin=*,itemsep=1pt,topsep=2pt,parsep=0pt}
\newcolumntype{Y}{>{\raggedright\arraybackslash}X}

\usepackage[mathlines,switch]{lineno}

\begin{document}

\title{\fontsize{23}{23}\selectfont FusionArbiter: Evidence-Constrained Agentic Reasoning for Reliable Remote Sensing Image Fusion
  
\author{Chuang Liu\,\orcidlink{0009-0001-8246-3417}, Xiao Wu\,\orcidlink{0009-0004-8970-764X}, Mi Wang\,\orcidlink{0000-0003-2799-5987},~\IEEEmembership{Member,~IEEE,} Bin Ren\,\orcidlink{0000-0002-9790-1504}, Ting-Zhu Huang\,\orcidlink{0000-0001-7766-230X},~\IEEEmembership{Member,~IEEE,} \\ and Liang-Jian Deng\,\orcidlink{0000-0003-3178-9772},~\IEEEmembership{Senior Member,~IEEE}}
\thanks{This research was supported in part by the National Science Fund for Distinguished Young Scholars (Grant No. 62425102). \textit{(Corresponding author: Mi Wang.)} 

Chuang Liu and Mi Wang are with the State Key Laboratory of Information Engineering in Surveying, Mapping, and Remote Sensing, Wuhan University, Wuhan 430079, China. Mi Wang is also with the Hubei Luojia Laboratory, Wuhan 430079, China and Oriental Space Port Research Institute, Yantai 265100, China  (e-mail: chuang.liu@whu.edu.cn, wangmi@whu.edu.cn).

Xiao Wu, Ting-Zhu Huang, and Liang-Jian Deng are with the School of Mathematical Sciences, University of Electronic Science and Technology of China, Chengdu, China (e-mail: wxwsx1997@gmail.com, tingzhuhuang@126.com, liangjian.deng@uestc.edu.cn).

Bin Ren is with the Mohamed bin Zayed University of Artificial Intelligence, Abu Dhabi, United Arab Emirates (e-mail: bin.ren@mbzuai.ac.ae).
}}


\maketitle


\begin{abstract}
Remote sensing image fusion (RSIF) performance depends on sensor observations, model implementations, checkpoints, and evaluation protocols, yet high reconstruction quality alone does not establish
the validity of experimental conclusions. The fundamental challenge lies not in variations across experimental conditions, but in transferring assumptions and evidence between settings without verifying their continued applicability. We propose FusionArbiter, an evidence-constrained agentic framework that transforms implementation-dependent assumptions into verifiable experimental decisions. A source-conditioned learner generates typed constraint programs with traceable evidence pointers
and abstention, while evidence-grounded verification guides stage-aware action arbitration and dependency-aware reassessment. Result admissibility and comparability checks, together with checkpoint
selection, further distinguish experimental eligibility from quality preference. Across eight fusion architectures and six datasets (all derived from real satellite data, including on-orbit data from the recently launched DFHY-HS satellite), FusionArbiter achieves 92.37\% constraint-program accuracy and 95.00\% verified workflow completion. Compared with full recomputation, dependency-aware reassessment reduces re-executed operations by 64.4\%. Sensor- and metric-dependent model rankings further reveal the conditional nature of fusion performance comparisons. By establishing the evidential basis of experimental decisions, FusionArbiter advances RSIF beyond performance measurement toward verifiable and scientifically justified conclusions.
\end{abstract}


\begin{figure*}[!t]
    \centering
    \includegraphics[width=\linewidth]{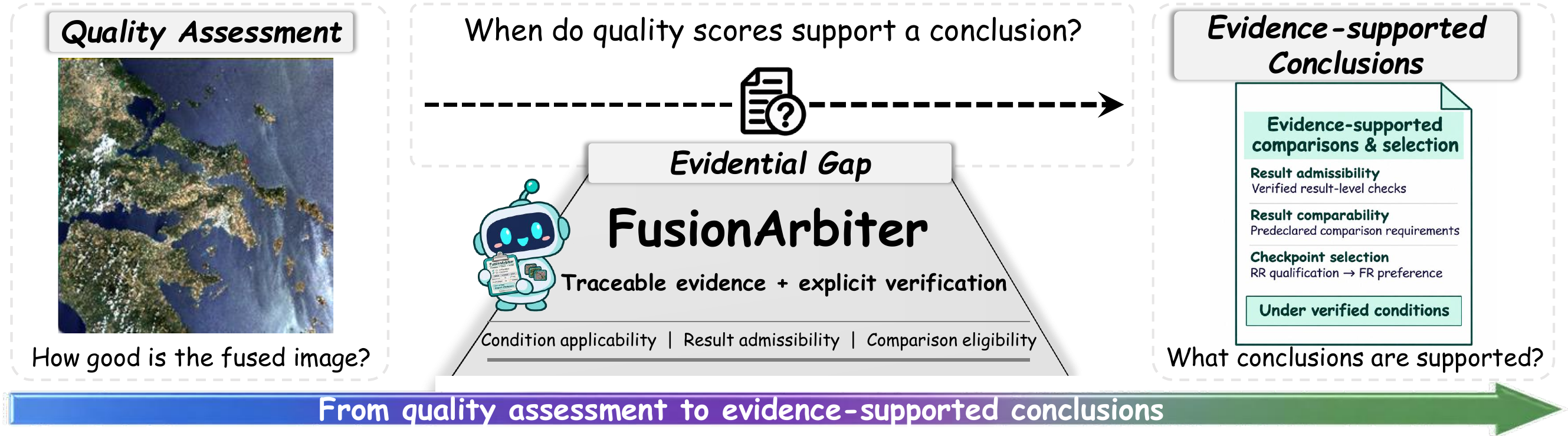}
    \caption{
    Motivation of FusionArbiter.
    FusionArbiter bridges fusion quality assessment and
    evidence-supported experimental conclusions.
    As an evidence-constrained agentic framework, it checks
    the conditions behind each comparison, links performance
    claims to traceable evidence, and revisits affected decisions
    when experimental conditions change, supporting reliable
    and reproducible comparisons.
    }
    \label{fig:motivation}
\end{figure*}

\section{Introduction}
\label{sec:introduction}

Remote sensing image fusion (RSIF) combines complementary
observations to recover spatial detail and spectral
information~\cite{Yokoya2017Review,Dian2021Guidelines}.
Quality scores characterize reconstruction under specific
experimental conditions, whose validity and compatibility
must be established for the intended comparison~\cite{4305344,10706703}.
When assumptions or evaluation records are reused across
sensors, implementations, checkpoints, or protocols without
revalidation, conclusions can exceed the scope of their
supporting evidence~\cite{6998089,wald1997assessment}.
As illustrated in Figure~\ref{fig:motivation}, reliable RSIF requires an explicit link between quality assessment and evidence-supported conclusions.

Research has advanced reconstruction and quality
assessment~\cite{Yan2025Review}.
Model-driven methods incorporate observation models and
image priors~\cite{7000523,DURAN201778};
learning-based methods, deep unfolding, and adaptation
improve reconstruction under diverse
conditions~\cite{9841513,Bandara_2022_CVPR,Xie_2019_CVPR,8334206,Zhang_2020_CVPR}.
Reduced-resolution (RR) evaluation and full-resolution (FR)
no-reference assessment provide complementary views of fusion
quality~\cite{wald1997assessment,alparone2008qnr,aiazzi2014hqnr},
while publicly available datasets, reference implementations,
and evaluation protocols support reproducible
benchmarking~\cite{vivone2021benchmark,deng2022benchmark,9578619}.
For each experiment, the assumptions of these methods and
metrics must be checked against the input images,
code, configuration, and weights.
A checkpoint preferred under RR evaluation, for example,
need not remain preferred under FR.

Tool-using and scientific agents support interactive
experimentation~\cite{yao2023react,huang2023mlagentbench}.
Recent Earth observation agents incorporate verification
and reliability-aware control~\cite{mu2026hirsagent,liu2026rsureagent,yamada2025aiscientistv2},
while research systems support iterative model development
and verified execution~\cite{kang2026ringmoclaw,zhao2026rsi4eo}.
In RSIF, experimental requirements must be linked to evidence
distributed across source files, configuration fields, and
checkpoints.
Even when a check is well defined, its applicability and
required inputs remain implementation-dependent.
Agents must identify and verify the relevant evidence,
use verification outcomes to select admissible actions,
and reassess affected requirements and results when
conditions change.

Based on these insights, we propose FusionArbiter,
an evidence-constrained agentic framework that translates
implementation-dependent assumptions into verifiable
experimental decisions.
A source-conditioned learner produces typed constraint
programs with traceable evidence pointers and abstention.
Grounding and explicit verification guide the selection
of admissible actions at each stage.
Dependency-aware reassessment identifies which requirements
and results need rechecking when supporting evidence changes.
Admissibility and comparability checks separate experimental
eligibility from quality preference.
Candidate checkpoints must first meet a predefined RR
quality threshold; the specified FR criterion determines
the final choice.
Our contributions are threefold:
\begin{itemize}

\item
We bridge the gap between fusion quality assessment and
evidence-supported conclusions through source-conditioned
constraint learning and explicit verification.

\item
We develop evidence-grounded action arbitration and
dependency-aware reassessment that separate experimental
eligibility from quality preference and enable RR-constrained
FR-oriented checkpoint selection.

\item
We curate an 18-band dataset from on-orbit observations
and evaluate eight architectures across six datasets spanning
four-, eight-, and eighteen-band satellite imagery, revealing
condition-dependent model rankings and assessing decision
validity and numerical consistency.

\end{itemize}


\section{FusionArbiter} \label{method}

\begin{figure*}[!t]
    \centering
    \includegraphics[width=\textwidth]{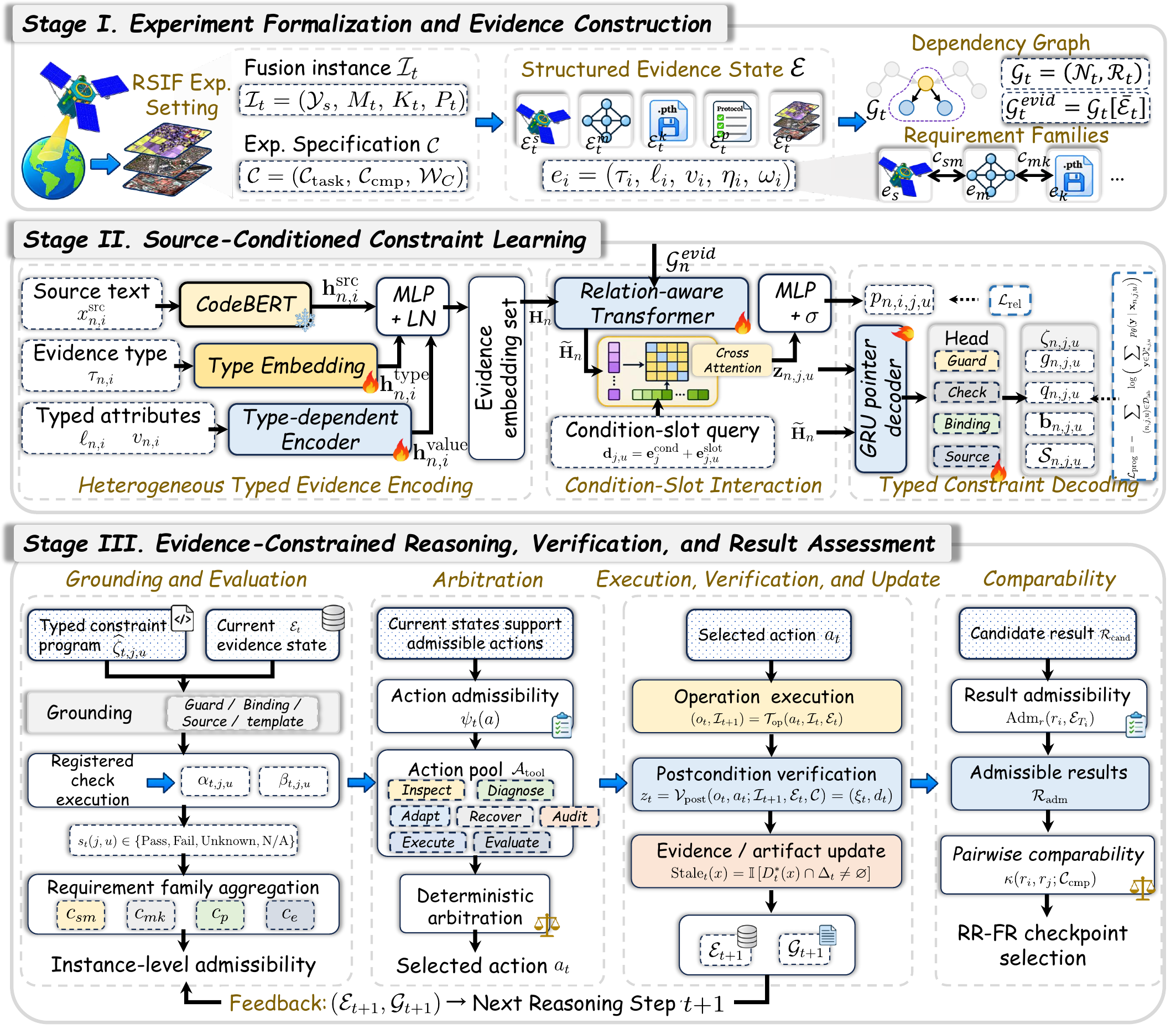}
    \caption{
    Overview of the FusionArbiter.
    Stage I formalizes experiments, recording source-linked
    evidence and dependencies.
    Stage II learns slot-conditioned typed constraint programs
    from heterogeneous evidence, with abstention.
    Stage III grounds and verifies constraints for admissible
    action selection.
    Verified execution outcomes update the evidence state
    and trigger dependency-aware reassessment.
}
    \label{fig:fusionarbiter_overview}
\end{figure*}

\subsection{Problem Formulation}
\label{sec:problem_formulation}

Let $\mathcal{Y}_s =
\{\mathbf{Y}_s^{(1)},\ldots,\mathbf{Y}_s^{(N)}\}$
denote complementary observations acquired under sensor
configuration $s$  ~\cite{10656870,TANG202228}. A model $M$ instantiated with
checkpoint $K$ produces a fused image
$\widehat{\mathbf{X}}=F_{M,K}(\mathcal{Y}_s)$. 
At reasoning step $t$, the fusion instance is defined as
\begin{equation}
\mathcal{I}_t =
\left(\mathcal{Y}_s,M_t,K_t,P_t\right),
\label{eq:fusion_instance}
\end{equation}
where $M_t$ specifies the instantiated architecture and
configuration, $K_t$ identifies its parameter state,
and $P_t$ specifies the evaluation protocol, preprocessing,
and metric configuration.
The experiment follows a predeclared specification
\begin{equation}
\mathcal{C} =
\left(
\mathcal{C}_{\mathrm{task}},
\mathcal{C}_{\mathrm{cmp}},
\mathcal{W}_{\mathcal{C}}
\right),
\label{eq:task_specification}
\end{equation}
established from the experiment configuration
and associated task and tool contracts.
Here, $\mathcal{C}_{\mathrm{task}}$ specifies task requirements,
authorized configuration revisions, resource limits, and
source-authority rules;
$\mathcal{C}_{\mathrm{cmp}}$ specifies evaluation and comparison
requirements; and $\mathcal{W}_{\mathcal{C}}=(V_{\mathcal{C}},E_{\mathcal{C}})$
specifies the required processing stages and their
dependencies.

Pre-execution consistency is assessed through
four requirement families:
sensor--model consistency $c_{sm}$,
model--checkpoint compatibility $c_{mk}$,
protocol and metric applicability $c_p$, and
pre-execution feasibility $c_e$.
These families respectively assess
observation--model alignment, checkpoint
compatibility, evaluation prerequisites,
and execution environment and resource requirements.
For each family $j$, let
$\mathcal{U}_j^{\mathrm{mand}}$ denote its mandatory requirement
slots under the current instance and specification.
Each $u\in\mathcal{U}_j^{\mathrm{mand}}$ represents one
atomic requirement, with state
\begin{equation}
s_t(j,u)\in
\{\mathrm{Pass},\mathrm{Fail},\mathrm{Unknown},\mathrm{N/A}\}.
\label{eq:atomic_requirement_states}
\end{equation}
Here, $\mathrm{Pass}$ indicates verified satisfaction,
$\mathrm{Fail}$ an established violation,
$\mathrm{Unknown}$ unresolved applicability,
binding, or evidence, and $\mathrm{N/A}$
verified inapplicability.
Given the current evidence state $\mathcal{E}_t$, the
family-level indicator is
\begin{equation}
c_j(\mathcal{I}_t,\mathcal{E}_t)
=
\prod_{u\in\mathcal{U}_j^{\mathrm{mand}}}
\mathbb{I}\left[
s_t(j,u)\in\{\mathrm{Pass},\mathrm{N/A}\}
\right],
\label{eq:family_requirement_aggregation}
\end{equation}
where $\mathbb{I}[\cdot]$ is the indicator function.
Pre-execution admissibility is then defined as
\begin{equation}
\operatorname{Adm}(\mathcal{I}_t,\mathcal{E}_t)
=
\prod_{j\in\{sm,mk,p,e\}}
c_j(\mathcal{I}_t,\mathcal{E}_t).
\label{eq:instance_admissibility}
\end{equation}
Pre-execution admissibility requires all mandatory
requirements to be verified as satisfied or
inapplicable.

\subsection{Source-Conditioned Constraint Learning}
\label{sec:decision_evidence}

As shown in Figure~\ref{fig:fusionarbiter_overview},
the learner maps heterogeneous experimental evidence to implementation-specific typed constraint programs for each mandatory slot $(j,u)$, with source pointers supporting subsequent grounding and verification.

\noindent\textbf{Evidence representation:}
The active evidence state is
\begin{equation}
\mathcal{E}_{t}
=
\left(
\mathcal{E}_{t}^{s},
\mathcal{E}_{t}^{m},
\mathcal{E}_{t}^{k},
\mathcal{E}_{t}^{p},
\mathcal{E}_{t}^{o}
\right),
\label{eq:evidence_state}
\end{equation}
containing sensor, model, checkpoint, protocol, and observation records, respectively. Each record is represented as
\begin{equation}
e_i=
\left(
\tau_i,\ell_i,v_i,\eta_i,\omega_i
\right),
\label{eq:evidence_record}
\end{equation}
where $\tau_i$ is the evidence type, $\ell_i$ the attribute name, $v_i$ the observed value, $\eta_i$ the verification status, and $\omega_i$ the provenance metadata.
These records characterize the observation,
implementation, and evaluation conditions of
the current RSIF, including spectral
bands, spatial scale ratios, model input
assignments, parameter structures, and evaluation
prerequisites. Provenance metadata associate each
record with its source span, implementation version,
configuration scope, and declared dependencies.
Together, the typed attributes and their supporting
sources enable the learner to generate
requirement-specific bindings, whose applicability
and satisfaction are subsequently established
through grounding and registered checks.
The parsed provenance and declared configuration
dependencies define a graph
\begin{equation}
\mathcal{G}_t=
(\mathcal{N}_t,\mathcal{R}_t),
\label{eq:evidence_graph}
\end{equation}
where $\mathcal{N}_t$ contains versioned evidence,
implementation, checker, constraint-program,
assessment, artifact, and evaluation records,
while $\mathcal{R}_t$ links dependent records
to their supporting records through traceable
source relationships, declared dependencies,
and verified artifact lineage.
For constraint learning, the evidence-induced subgraph is
\begin{equation}
\begin{aligned}
\overline{\mathcal{E}}_t
=
\bigcup_{\alpha\in\{s,m,k,p,o\}}
\mathcal{E}_t^\alpha,
\quad\mathcal{G}_t^{\mathrm{evid}}
=\mathcal{G}_t[\overline{\mathcal{E}}_t].
\end{aligned}
\label{eq:evidence_induced_graph}
\end{equation}
It contains only evidence records and their parsed
provenance or declared dependencies available before
prediction. 

\noindent\textbf{Heterogeneous typed evidence encoding:}
Heterogeneous evidence is represented through
source semantics, evidence types, and typed
attribute values. For training instance $n$,
these complementary representations are
\begin{equation}
\begin{aligned}
\mathbf{h}_{n,i}^{src}
&=
f_{\mathrm{CodeBERT}}(x_{n,i}^{src}),\\
\mathbf{h}_{n,i}^{type}
&=
\operatorname{Emb}(\tau_{n,i}),\\
\mathbf{h}_{n,i}^{value}
&=
\phi_{\tau_{n,i}}(\ell_{n,i},v_{n,i}).
\end{aligned}
\label{eq:typed_evidence_components}
\end{equation}
Here, $f_{\mathrm{CodeBERT}}$
\cite{feng2020codebert} is a shared frozen encoder,
$x_{n,i}^{src}$ denotes the associated source
span or its textual serialization,
$\operatorname{Emb}$ encodes evidence types,
and $\phi_{\tau_{n,i}}$ handles numerical,
categorical, and structured attributes.
The representations are integrated into
a 128-dimensional evidence embedding:
\begin{equation}
\mathbf{h}_{n,i}
=
\operatorname{LN}
\left(
\operatorname{MLP}
\left[
\mathbf{h}_{n,i}^{src};
\mathbf{h}_{n,i}^{type};
\mathbf{h}_{n,i}^{value}
\right]
\right),
\label{eq:typed_evidence_encoding}
\end{equation}
where $[\cdot;\cdot;\cdot]$ denotes concatenation,
and $\operatorname{MLP}$ and $\operatorname{LN}$
denote a multilayer perceptron and layer
normalization, respectively.
The resulting evidence set is
$\mathbf{H}_n=\{\mathbf{h}_{n,i}\}_{i=1}^{N_n}$,
with $N_n$ records.
Original typed values and provenance pointers
are retained for subsequent verification.

\noindent\textbf{Dependency-aware condition--slot interaction:}
To capture dependencies, scaled dot-product attention
\cite{vaswani2017attention} is augmented
with evidence-type and declared-relation biases:
\begin{equation}
\begin{aligned}
a_{n,ik}^{(h)}
={}&
\frac{
(W_Q^{(h)}\mathbf{h}_{n,i})^\top
(W_K^{(h)}\mathbf{h}_{n,k})
}{\sqrt{d_h}}
+
b_{\tau_{n,i},\tau_{n,k}}^{(h)}
+
b_{r_{n,ik}}^{(h)}.
\end{aligned}
\label{eq:relation_aware_attention}
\end{equation}
The bias respectively encode
evidence-type interactions and relations
from $\mathcal{G}_n^{\mathrm{evid}}$,
with a null relation for unconnected records.
A two-layer, four-head relation-aware
Transformer encoder \cite{ying2021graphormer} without absolute
position embeddings yields
\begin{equation}
\widetilde{\mathbf{H}}_n
=
\operatorname{RelationalTransformer}
\left(
\mathbf{H}_n,
\mathcal{G}_n^{\mathrm{evid}}
\right),
\label{eq:relational_set_encoding}
\end{equation}
For each requirement slot $(j,u)$,
the condition--slot query combines
family and slot embeddings:
\begin{equation}
\mathbf{d}_{j,u}
=
\mathbf{e}_{j}^{cond}
+
\mathbf{e}_{j,u}^{slot},
\label{eq:condition_slot_query}
\end{equation}
which attends to the encoded evidence:
\begin{equation}
\mathbf{z}_{n,j,u}
=
\operatorname{CrossAttn}
\left(
\mathbf{d}_{j,u},
\widetilde{\mathbf{H}}_n,
\widetilde{\mathbf{H}}_n
\right).
\label{eq:slot_conditioned_evidence}
\end{equation}
An auxiliary association head estimates
evidence--slot relevance:
\begin{equation}
p_{n,i,j,u}
=
\sigma\left(
\operatorname{MLP}_{\theta}
\left[
\widetilde{\mathbf{h}}_{n,i};
\mathbf{z}_{n,j,u};
\widetilde{\mathbf{h}}_{n,i}
\odot\mathbf{z}_{n,j,u}
\right]
\right),
\label{eq:slot_evidence_association}
\end{equation}
where $\odot$ denotes element-wise multiplication
and $\sigma$ is the sigmoid function.
Evidence--slot annotations provide auxiliary supervision
for slot-specific evidence alignment.

\noindent\textbf{Slot-conditioned typed constraint decoding:}
A single-layer GRU pointer decoder
\cite{cho2014learning,vinyals2015pointer},
with a 128-dimensional hidden state initialized
from $\mathbf{z}_{n,j,u}$, attends to
$\widetilde{\mathbf{H}}_n$ to generate
a typed constraint program:
\begin{equation}
\zeta_{n,j,u}
=
\left(
j,u,g_{n,j,u},q_{n,j,u},
\mathbf{b}_{n,j,u},\mathcal{S}_{n,j,u}
\right),
\label{eq:typed_constraint_program}
\end{equation}
where $g_{n,j,u}$ is the applicability guard,
$q_{n,j,u}$ the registered checking primitive,
$\mathbf{b}_{n,j,u}$ the attribute bindings,
and $\mathcal{S}_{n,j,u}$ the supporting
source pointers.
A constrained grammar restricts decoding
to registered typed checks, applicability
guards, and type-compatible attribute pointers.
Each mandatory slot corresponds to one atomic
check, with independent checks assigned
to separate slots.
Let $\mathcal{Z}_{n,j,u}$ denote the set of
grammar- and type-consistent candidate programs.
The decoder produces
\begin{equation}
\widehat{\zeta}_{n,j,u}
\in
\mathcal{Z}_{n,j,u}\cup\{\bot\},
\label{eq:slot_decoder_output}
\end{equation}
where $\bot$ denotes abstention when
the available evidence cannot support
a required binding.

\noindent\textbf{Supervision and learning objective:}
Constraint learning jointly supervises
program generation and evidence--slot association.
For each annotated query $(n,j,u)$,
the input is
$\mathbf{x}_{n,j,u}=
(\mathcal{E}_n,\mathcal{G}_n^{\mathrm{evid}},j,u)$,
and $\mathcal{Y}_{n,j,u}^{\star}$ contains
the valid serialized targets, including
equivalent validated programs when available.
The program-generation objective is
\begin{equation}
\mathcal{L}_{\mathrm{prog}}
=
-\sum_{(n,j,u)\in\mathcal{D}_{\mathrm{lab}}}
\log
\sum_{\mathbf{y}\in\mathcal{Y}_{n,j,u}^{\star}}
p_{\theta}
\left(
\mathbf{y}\mid\mathbf{x}_{n,j,u}
\right).
\label{eq:constraint_program_loss}
\end{equation}
For evidence--slot association,
$m_{n,i,j,u}\in\{0,1\}$ denotes the
annotation of evidence $i$ for slot $(j,u)$,
and $\mathcal{P}_{\mathrm{lab}}$ contains
the annotated pairs.
Positive associations include operands
and supporting or conflicting evidence,
whereas negative associations require
explicit irrelevance annotations.
Unannotated pairs are excluded.
The association loss is
\begin{equation}
\mathcal{L}_{\mathrm{rel}}
=
\sum_{(n,i,j,u)\in\mathcal{P}_{\mathrm{lab}}}
\operatorname{BCE}
\left(
m_{n,i,j,u},p_{n,i,j,u}
\right),
\label{eq:evidence_association_loss}
\end{equation}
where $\operatorname{BCE}$ is binary
cross-entropy \cite{ZHENG2022108717}. 
The objective is
$\mathcal{L}=\mathcal{L}_{\mathrm{prog}}+
\mathcal{L}_{\mathrm{rel}}$.
At runtime, the learned model generates
slot-specific constraint programs and
evidence associations from the current
evidence state and its dependency graph.

\subsection{Evidence-Constrained Reasoning}
\label{sec:evidence_reasoning}

As illustrated in Stage III of
Figure~\ref{fig:fusionarbiter_overview},
decoded constraint programs are grounded
in the current RSIF experiment and evaluated
through registered checks.
The resulting requirement states support
stage-aware action arbitration.

\noindent\textbf{Grounding and requirement assessment:}
For each mandatory slot $(j,u)$, grounding
validates the decoded program
$\widehat{\zeta}_{t,j,u}$ against the current
evidence, resolving its applicability,
attribute bindings, and supporting sources.
A successfully grounded program is denoted
by $\zeta_{t,j,u}$.
Let $\alpha_{t,j,u}\in\{0,1,\bot\}$
indicate inapplicability, applicability,
or an unresolved condition, respectively.
For applicable requirements,
$\beta_{t,j,u}\in\{0,1,\bot\}$ denotes
the registered check outcome.
The requirement state is
\begin{equation}
s_t(j,u)=
\begin{cases}
\mathrm{Unknown},
& \widehat{\zeta}_{t,j,u}=\bot,\\
\mathrm{N/A},
& \alpha_{t,j,u}=0,\\
\mathrm{Pass},
& \alpha_{t,j,u}=1,\ \beta_{t,j,u}=1,\\
\mathrm{Fail},
& \alpha_{t,j,u}=1,\ \beta_{t,j,u}=0,\\
\mathrm{Unknown},
& \text{otherwise}.
\end{cases}
\label{eq:grounded_requirement_states}
\end{equation}
Unresolved bindings and conflicting evidence
cannot establish verified satisfaction.
Each assessment retains the checked operands,
registered checker, and supporting source
versions for subsequent reassessment.

\noindent\textbf{Action admissibility:}
The workflow $\mathcal{W}_{\mathcal{C}}$
determines the active stage $v_t$ as the
earliest unfinished stage with completed
predecessors, using the declared stage order
to resolve ties.
For each registered action
$a\in\mathcal{A}_{\mathrm{tool}}$,
admissibility is defined as
\begin{equation}
\begin{aligned}
\psi_t(a)
={}&
g_t^{\mathrm{stage}}(a)
\gamma_t^{\mathrm{tool}}(a)\\
&\times
\prod_{(j,u)\in\mathcal{U}_{\mathrm{pre}}(a)}
\gamma_{t,j,u}
\left(
a,s_t(j,u),\mathcal{E}_t;
\mathcal{C}_{\mathrm{task}}
\right),
\end{aligned}
\label{eq:action_admissibility}
\end{equation}
where the three terms enforce stage eligibility,
operation-specific availability and permissions,
and prerequisite requirement states,
respectively.
Here, $\mathcal{U}_{\mathrm{pre}}(a)$
contains the prerequisite slots of action $a$.
Unlike the family-level feasibility check $c_e$,
$\gamma_t^{\mathrm{tool}}(a)$ concerns
an individual operation.

An Unknown requirement may permit evidence
inspection but prevents execution that depends
on the unresolved information.
Fusion execution requires all mandatory slots
of the active stage to be $\mathrm{Pass}$ or $\mathrm{N/A}$.
Accordingly, $\mathcal{A}_t^{\mathrm{front}}$
contains admissible actions that address
$\mathrm{Fail}$ or $\mathrm{Unknown}$ slots or complete the active stage.

\noindent\textbf{Action selection and termination:}
The controller prioritizes diagnosis, evidence
inspection, authorized adaptation or recovery,
and subsequent execution or evaluation.
The next admissible action is selected by
\begin{equation}
\Pi(\mathcal{A}_{t}^{\mathrm{front}})
=
\operatorname*{arg\,min}^{\mathrm{lex}}_
{a\in\mathcal{A}_{t}^{\mathrm{front}}}
\left(
\operatorname{priority}(a),
\operatorname{cost}(a),
\operatorname{id}(a)
\right),
\label{eq:deterministic_arbitration}
\end{equation}
where priority, declared cost, and stable
action identifier determine the lexicographic
order. Repeated actions with unchanged inputs
are suppressed unless new evidence or an
authorized retry condition is available.

Let $B_t$ denote the remaining tool-call
budget. $\operatorname{Done}_t$ indicates
completion of all required stages, mandatory
checks, requested outputs, result-level checks,
and any requested comparisons or checkpoint
selection. A diagnosed conflict is blocking
when no authorized repair is available.
\begin{equation}
a_t=
\begin{cases}
\mathrm{Complete},
& \operatorname{Done}_t=1,\\
\mathrm{Block},
& \text{a blocking conflict exists},\\
\mathrm{Unresolved},
& B_t=0\ \text{or}\
\mathcal{A}_t^{\mathrm{front}}=\varnothing,\\
\Pi(\mathcal{A}_t^{\mathrm{front}}),
& \text{otherwise}.
\end{cases}
\label{eq:control_termination_policy}
\end{equation}

\subsection{Verification and State Update}
\label{sec:verification_update}

\noindent\textbf{Operation verification:}
Each selected nonterminal action is executed
through its registered RSIF tool,
$(o_t,\mathcal{I}_{t+1})=
\mathcal{T}_{\mathrm{op}}
(a_t,\mathcal{I}_t,\mathcal{E}_t)$,
where $o_t$ records the execution outcome,
generated artifacts, actual configuration,
and provenance.
Operations without configuration changes
satisfy $\mathcal{I}_{t+1}=\mathcal{I}_t$.
Postcondition verification produces
$z_t=(\xi_t,d_t)=
\mathcal{V}_{\mathrm{post}}
(o_t,a_t;\mathcal{I}_{t+1},
\mathcal{E}_t,\mathcal{C})$.
Here, $\xi_t$ indicates whether all mandatory
postconditions are $\mathrm{Pass}$ or $\mathrm{N/A}$, while $d_t$
retains individual outcomes and unresolved
evidence. Verification covers fusion-output
integrity, evaluation applicability, and
consistency with the actual configuration and provenance.

\noindent\textbf{Dependency-aware evidence update:}
Grounded assessments retain dependencies
on their applicability guards, registered
checkers, bound attributes, and supporting
source versions. Fusion outputs and evaluation
records similarly depend on their generating
configurations and upstream records.
For each record $x\in\mathcal{N}_t$,
let $D_t^*(x)$ include $x$ and all supporting
records reachable from $x$ in the pre-update
graph $\mathcal{G}_t$.
Let $\Delta_t$ contain the old versioned
dependency identifiers superseded or invalidated
by the current operation.
A record is stale when
\begin{equation}
\operatorname{Stale}_t(x)
=
\mathbb{I}
\left[
D_t^*(x)\cap\Delta_t
\neq\varnothing
\right].
\label{eq:dependency_invalidation}
\end{equation}

The evidence state and dependency graph
are updated as
\begin{equation}
\begin{aligned}
(\mathcal{E}_{t+1},\mathcal{G}_{t+1})
={}&
U_{\mathrm{evid}}
(\mathcal{E}_t,\mathcal{G}_t,
o_t,z_t,\Delta_t;
\mathcal{I}_t,\mathcal{I}_{t+1}),
\end{aligned}
\label{eq:evidence_update}
\end{equation}
incorporating verified outcomes and replacement
versions. Stale assessments and derived results
are excluded from active support, while
historical records retain their original
configuration and provenance.
This permits selective reassessment without repeating unaffected fusion
operations.

\subsection{Result Admissibility and Comparability}
\label{sec:result_admissibility}

\noindent\textbf{Result admissibility:}
Let $\mathcal{R}_{\mathrm{cand}}$ denote
the candidate results, with
$r_a=(\widehat{\mathbf{X}}_a,\mathbf{m}_a,\nu_a)$
containing the fused image, quality measurements,
and execution provenance.
Given the mandatory result-level checks
$\mathcal{J}_r^{\mathrm{mand}}(\mathcal{C})$,
admissibility is defined as
\begin{equation}
\begin{aligned}
\operatorname{Adm}_r(r_a,\mathcal{E}_t)
=
\prod_{q\in\mathcal{J}_r^{\mathrm{mand}}(\mathcal{C})}
\mathbb{I}
\left[
s_t^{r_a}(q)
\in\{\mathrm{Pass},\mathrm{N/A}\}
\right],
\label{eq:result_admissibility}
\end{aligned}
\end{equation}
where $s_t^{r_a}(q)$ is the verified state
of result-level check $q$.
These checks establish output integrity,
evaluation completeness, metric applicability,
and configuration consistency.
Only results with
$\operatorname{Adm}_r(r_a,\mathcal{E}_t)=1$
belong to $\mathcal{R}_{\mathrm{adm}}$.
Results affected by invalidated dependencies
are excluded until revalidation.

\noindent\textbf{Result comparability:}
Admissibility alone does not establish
comparability. Under the predeclared
comparison specification
$\mathcal{C}_{\mathrm{cmp}}$,
two admissible results are comparable when
\begin{equation}
\kappa(r_a,r_b;\mathcal{C}_{\mathrm{cmp}})
=
\prod_{q\in\mathcal{Q}_{\mathrm{cmp}}}
\chi_q(r_a,r_b;\mathcal{C}_{\mathrm{cmp}}),
\label{eq:comparability_check}
\end{equation}
equals one, where $\mathcal{Q}_{\mathrm{cmp}}$
contains the required comparison checks and
$\chi_q\in\{0,1\}$ denotes their satisfaction.
These checks cover metric definitions,
preprocessing, spatial support, evaluation
samples, and implementation compatibility.
Direct score comparisons require compatible
conditions, while cross-sensor or
cross-protocol comparisons follow their
predeclared designs.

\noindent\textbf{RR-constrained FR-oriented checkpoint selection:}
Checkpoint selection enforces RR qualification
before FR-oriented preference.
After compatibility checks and predeclared
technical exclusions, the RR-qualified set is
\begin{equation}
\mathcal{K}_{\mathrm{fit},t}
=
\left\{
K\in\mathcal{K}_{\mathrm{sel},t}^{R}
\mid R(K)\geq R_{\min}
\right\},
\label{eq:rr_qualified_checkpoints}
\end{equation}
where $\mathcal{K}_{\mathrm{sel},t}^{R}$
contains RR-screening candidates,
$R(K)$ is the direction-normalized RR score,
and $R_{\min}$ is the predefined threshold.
Among FR-eligible candidates
$\mathcal{K}_{\mathrm{sel},t}^{F}
\subseteq\mathcal{K}_{\mathrm{fit},t}$,
the selected checkpoint satisfies
\begin{equation}
K^\star
\in
\operatorname*{arg\,max}_{
K\in\mathcal{K}_{\mathrm{sel},t}^{F}}
F(K),
\label{eq:rr_fr_constrained_selection}
\end{equation}
where $F(K)$ is the direction-normalized
FR screening score.
Both stages require nonempty candidate sets
and complete, verified scores.
Technical exclusions are predefined and
score-independent; selection criteria are
fixed in advance, with ties resolved by
the RR score and then the earlier epoch.
FR screening and final assessment use
disjoint observations, with scenes used
for RR selection also excluded from
the independent final FR assessment.

\section{Experiments}
\label{sec:experiments}

\subsection{Experimental Setup}
\label{sec:experimental_setup}

We evaluate FusionArbiter using eight fusion architectures across six datasets. GF2, QB, and SV1 provide four-band MSI observations, while WV3 and WV2 provide eight-band MSI observations \cite{deng2022benchmark,9578619,Peng_2024}.
OSE1 is an 18-band HSI benchmark constructed from DFHY-HS01 on-orbit observations \cite{11774856}. The evaluated architectures include FusionNet~\cite{9240949}, MUCNN~\cite{mucnn}, LGTEUN~\cite{li2023local}, AWFLN~\cite{10034991}, SSUN-Net~\cite{SSUNNet2025}, RAMSF~\cite{10934049}, PreMix~\cite{CUI202522}, and
UCLN~\cite{liu2026ucln}.
All experiments use a spatial scale ratio of four. 
For constraint learning, we split the data by source implementation, keeping all variants of the same implementation in the same split. Unless otherwise specified in the ablation studies, all arbitration variants use the same fusion checkpoints, checkers, evidence, and tool-call budgets.
Models are trained and evaluated using the fixed training, validation, and test splits of each dataset. All experiments are conducted on a compute node equipped with two Intel Xeon
Gold 6133 CPUs and two Nvidia GeForce RTX 4090 GPUs. Detailed descriptions are provided in the \textit{Supplementary Materials}.

\begin{figure*}[!t]
    \centering
    \includegraphics[width=\textwidth]{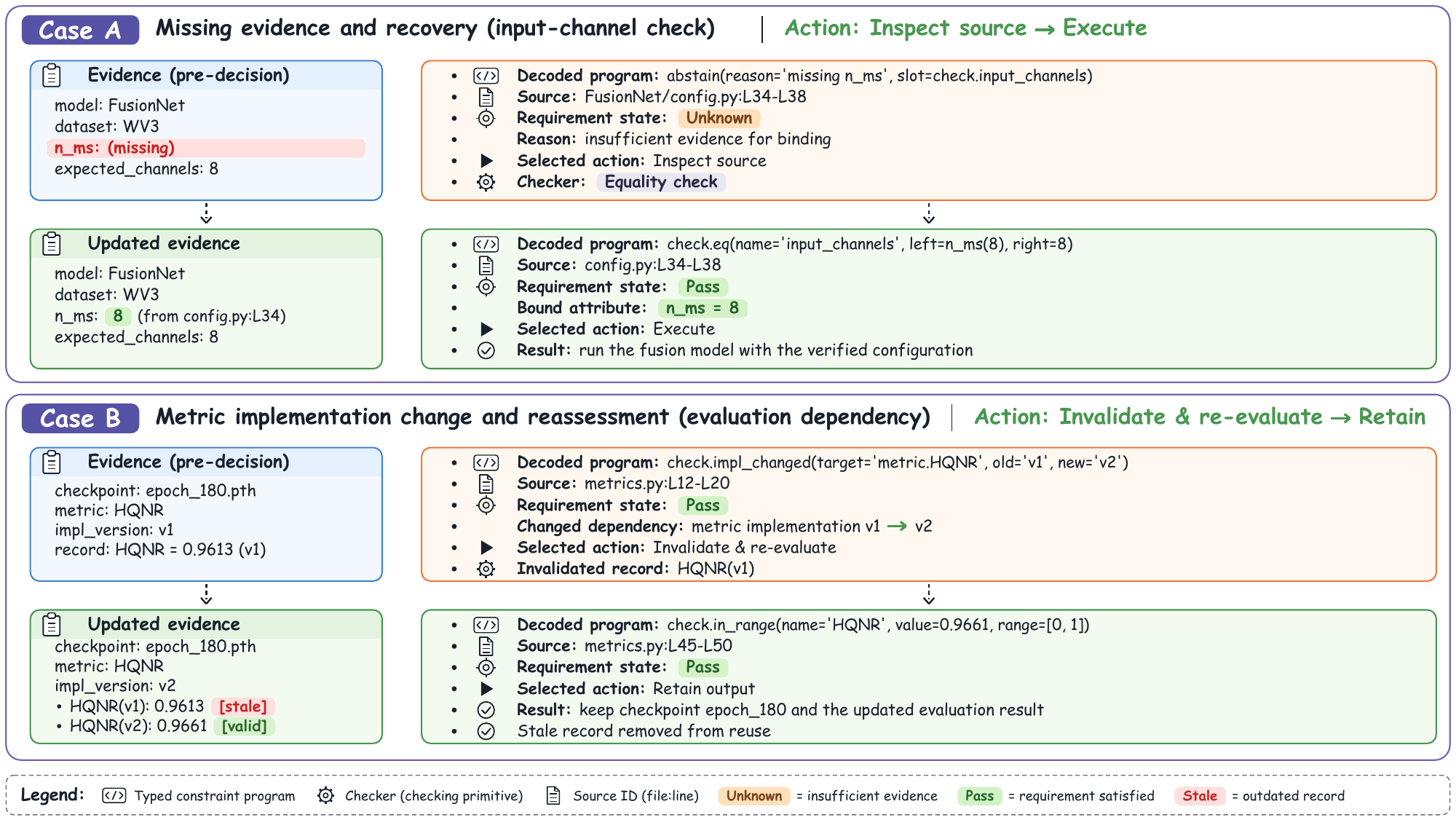}
    \caption{
    Evidence-grounded reasoning and reassessment.
    Case A resolves missing evidence before execution.
    Case B invalidates affected evaluation records
    after an implementation change while retaining
    the unaffected checkpoint.
    }
    \label{fig:evidence_grounded_reasoning}
\end{figure*}

\begin{figure*}[!t]
    \centering
    \includegraphics[width=\textwidth]{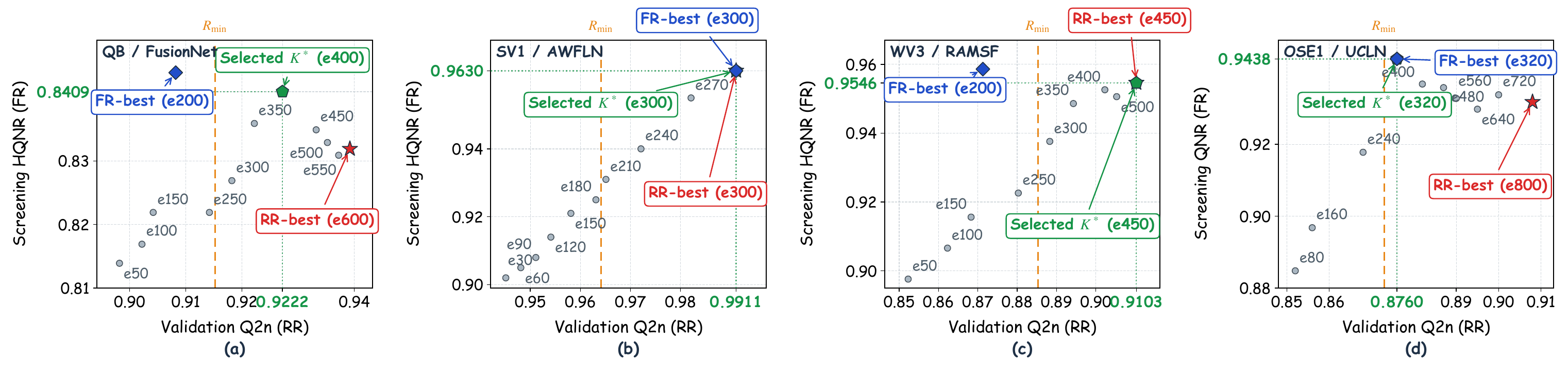}
    \caption{
    RR-constrained FR checkpoint selection.
    Checkpoints are plotted by RR validation
    and FR screening scores; dashed lines indicate
    $R_{\min}$.
    (a)--(d) illustrate four selection outcomes,
    comparing RR-best, FR-best, and constrained selections across configurations.
    }
    \label{fig:rr_constrained_checkpoint_selection}
\end{figure*}

\begin{figure}[!t]
    \centering
    \includegraphics[width=\linewidth]{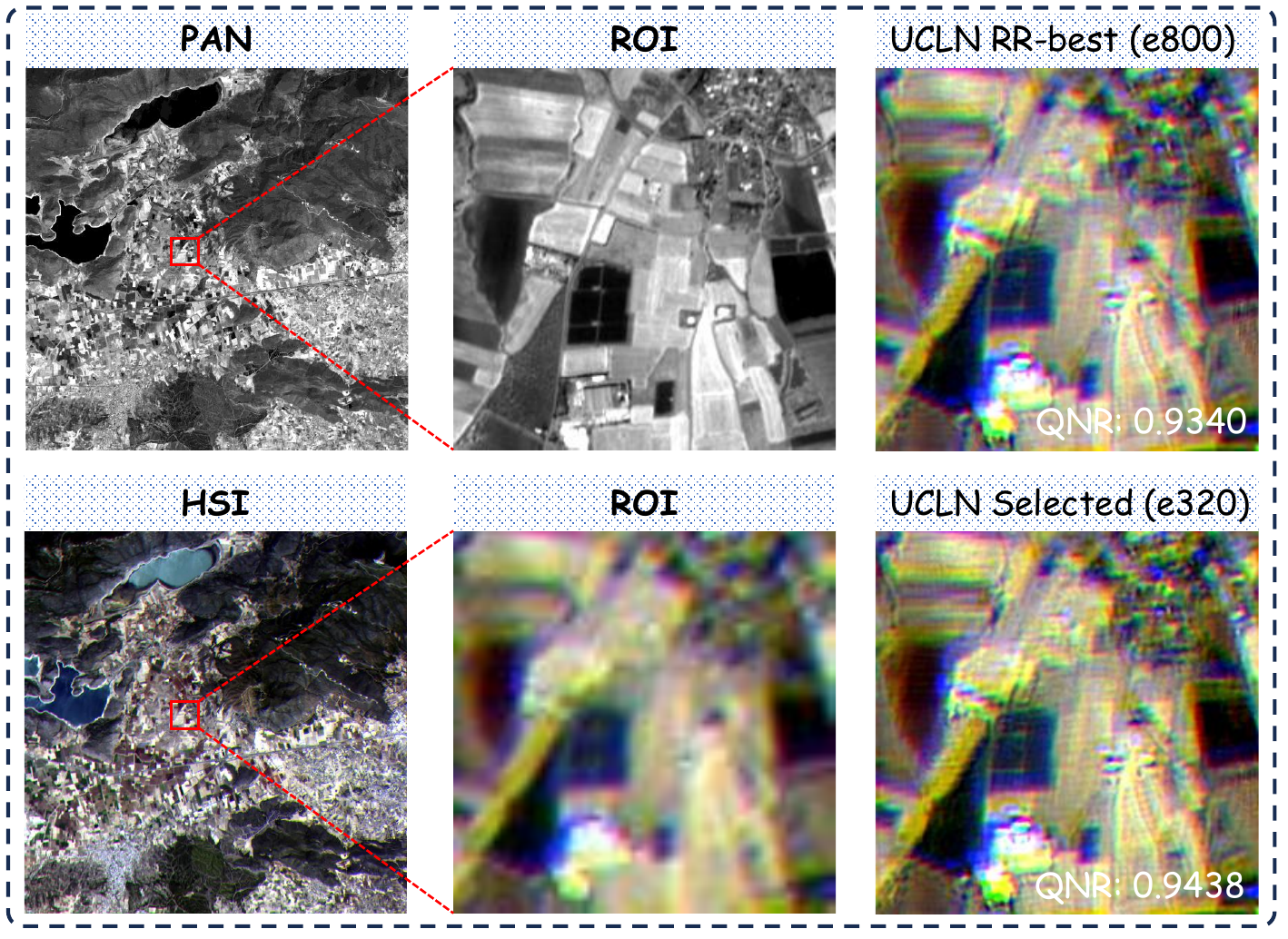}
    \caption{
    Qualitative comparison of UCLN checkpoints on OSE1.
    }
    \label{fig5}
\end{figure}

\begin{table}[t]
\centering
\caption{
Constraint learning and ablations
on held-out implementations.
Prog. Acc. denotes program accuracy,
Src. F1 denotes source-pointer F1,
V-Prec. denotes verified precision,
and Cov. denotes answerable-query coverage.
All values are percentages.
}
\label{tab:constraint_learning_methods}
\label{tab:constraint_learning_ablations}
\scriptsize
\setlength{\tabcolsep}{3pt}
\renewcommand{\arraystretch}{1.08}
\begin{tabular}{@{}lrrrr@{}}
\toprule
Method / Variant
& Prog. Acc.$\uparrow$
& Src. F1$\uparrow$
& V-Prec.$\uparrow$
& Cov.$\uparrow$ \\
\midrule
\multicolumn{5}{@{}l}{\textit{Baseline Comparisons}} \\
Rule-based binding
& 70.24 & 65.38 & \textbf{99.12} & 62.17 \\
Template retrieval
& 76.53 & 73.21 & 98.74 & 71.46 \\
Flat evidence encoder
& 85.87 & 82.64 & 98.51 & 81.32 \\
\midrule
\multicolumn{5}{@{}l}{\textit{Component Ablations}} \\
w/o source $\mathbf{h}_{n,i}^{src}$
& 85.26 & 80.73 & 99.03 & 82.41 \\
w/o value $\mathbf{h}_{n,i}^{value}$
& 88.14 & 89.52 & 98.84 & 86.35 \\
w/o relation $b_{r_{n,ik}}^{(h)}$
& 89.03 & 86.18 & 98.81 & 87.26 \\
w/o $\mathcal{L}_{\mathrm{rel}}$
& 90.21 & 87.43 & 98.89 & 88.57 \\
\midrule
\rowcolor{orange!5}
\textbf{FusionArbiter}
& \textbf{92.37}
& \textbf{90.46}
& 98.92
& \textbf{90.18} \\
\bottomrule
\end{tabular}
\end{table}

\begin{table}[t]
\centering
\caption{
Controlled admission and verified execution.
Admission covers 26 configurations
(9 admissible and 17 inadmissible),
while workflow evaluation includes 20 tasks.
Unsafe Rec. denotes inadmissible-case recall;
False Block denotes false-blocking rate.
Completion and Incomplete report terminal-state
frequencies, and Tool Calls is the mean per task.
All rates are percentages.
}
\label{tab:controlled_admission}
\label{tab:workflow_execution}
\scriptsize
\setlength{\tabcolsep}{2pt}
\renewcommand{\arraystretch}{1.08}
\resizebox{\columnwidth}{!}{%
\begin{tabular}{@{}lrrrrrr@{}}
\toprule
& \multicolumn{3}{c}{Controlled Admission}
& \multicolumn{3}{c}{Verified Execution} \\
\cmidrule(lr){2-4}
\cmidrule(l){5-7}
Method
& Acc.$\uparrow$
& Unsafe Rec.$\uparrow$
& False Block$\downarrow$
& Completion
& Incomplete
& Tool Calls$\downarrow$ \\
\midrule
Explicit-binding
& \textbf{100.00}
& \textbf{100.00}
& \textbf{0.00}
& 80.00
& 20.00
& 6.85 \\
ReAct \cite{yao2023react}
& 84.62
& 82.35
& 11.11
& 70.00
& 30.00
& 5.90 \\
Earth-Agent \cite{feng2026earthagent}
& 88.46
& 94.12
& 22.22
& 80.00
& 20.00
& 6.30 \\
Human expert
& 96.15
& \textbf{100.00}
& 11.11
& 90.00
& 10.00
& 7.60 \\
\midrule
Learned single-pass
& 92.31
& 88.24
& \textbf{0.00}
& 85.00
& 15.00
& \textbf{4.35} \\
\rowcolor{orange!5}
\textbf{FusionArbiter}
& \textbf{100.00}
& \textbf{100.00}
& \textbf{0.00}
& \textbf{95.00}
& \textbf{5.00}
& 5.15 \\
\bottomrule
\end{tabular}%
}
\end{table}


\begin{table}[t]
\centering
\caption{
Evidence reassessment after configuration changes.
Stale and Inc. Inv. denote stale-reuse and
incorrect-invalidation rates, respectively.
Re-exec. denotes re-executed operations,
and Time reports reassessment cost in ms.
Metric definitions and calculations are
provided in the \textit{Supplementary Materials}.
}
\label{tab:evidence_reassessment}
\scriptsize
\setlength{\tabcolsep}{3pt}
\renewcommand{\arraystretch}{1.08}
\begin{tabular}{@{}lrrrr@{}}
\toprule
Method
& Stale$\downarrow$
& Inc. Inv.$\downarrow$
& Re-exec.$\downarrow$
& Time$\downarrow$ \\
\midrule
Keep previous state
& 30.00
& \textbf{0.00}
& \textbf{0.00}
& \textbf{0.23} \\
Recompute everything
& \textbf{0.00}
& 90.00
& 8.00
& 1783.46 \\
ReAct \cite{yao2023react}
& 7.50
& 15.00
& 4.50
& 90,000 \\
Earth-Agent \cite{feng2026earthagent}
& 5.00
& 5.00
& 3.60
& 120,000 \\
Human expert
& \textbf{0.00}
& 2.50
& 3.25
& 300,000 \\
\rowcolor{orange!5}
\textbf{FusionArbiter}
& 2.50
& 2.50
& 2.85
& 621.37 \\
\bottomrule
\end{tabular}
\end{table}


\begin{table}[t]
\centering
\caption{
RR and FR results on OSE1.
Best and second-best values are bold
and underlined, respectively.
}
\label{tab:ose1-18band}

\scriptsize
\setlength{\tabcolsep}{2.5pt}
\renewcommand{\arraystretch}{1.12}

\begin{tabular}{@{}lrrrrrr@{}}
\toprule
& \multicolumn{3}{c}{RR evaluation}
& \multicolumn{3}{c}{FR evaluation} \\
\cmidrule(lr){2-4}
\cmidrule(l){5-7}
Method
& ERGAS$\downarrow$
& SAM$\downarrow$
& Q2n$\uparrow$  \cite{5159503}
& $D_{\lambda}\downarrow$
& $D_s\downarrow$
& QNR$\uparrow$ \cite{alparone2008qnr} \\
\midrule

FusionNet
& 2.0006
& 3.1321
& 0.8739
& \underline{0.0167}
& \textbf{0.0268}
& \textbf{0.9569} \\

MUCNN
& 1.9556
& 3.2446
& 0.7954
& 0.0412
& 0.0357
& 0.9245 \\

LGTEUN
& 2.1131
& 3.2969
& 0.8316
& 0.2010
& 0.1122
& 0.7103 \\

AWFLN
& 1.8599
& 3.0968
& \underline{0.9032}
& 0.0272
& 0.0341
& 0.9398 \\

SSUN-Net
& 1.6726
& 2.7410
& 0.8820
& 0.0269
& 0.0330
& 0.9411 \\

RAMSF
& \underline{1.4308}
& \underline{2.3708}
& 0.8851
& \textbf{0.0160}
& \underline{0.0279}
& \underline{0.9566} \\

PreMix
& \textbf{1.4145}
& \textbf{2.2693}
& \textbf{0.9422}
& 0.0182
& 0.0288
& 0.9536 \\

UCLN
& 1.7051
& 2.7223
& 0.8760
& 0.0237
& 0.0333
& 0.9438 \\

\bottomrule
\end{tabular}
\end{table}



\subsection{Source-Conditioned Constraint Learning}
\label{sec:exp_constraint_learning}

Table~\ref{tab:constraint_learning_methods} presents
constraint-learning performance and component
ablations on held-out implementations.
FusionArbiter outperforms all baselines in
program accuracy (92.37\%), source-pointer F1
(90.46\%), and answerable-query coverage (90.18\%),
while achieving 98.92\% verified precision.
Removing source semantics causes the largest
drop in program accuracy (7.11 percentage points).
Other ablations also reduce accuracy, highlighting
the complementary contributions of typed-value
encoding, relation-aware interaction, and
association supervision.

\subsection{Evidence-Constrained Reasoning}

\noindent\textbf{Admission and workflow execution:}
The learned single-pass baseline decides from
available evidence without iterative acquisition
or reassessment.
Table~\ref{tab:controlled_admission} shows that
FusionArbiter achieves 100.00\% admission accuracy
across 26 configurations, outperforming ReAct,
Earth-Agent, the human expert, and single-pass variant.
Across 20 workflow tasks, FusionArbiter achieves
95.00\% verified completion, exceeding the
human expert and all automated baselines.

\noindent\textbf{Dependency-aware reassessment:}
Table~\ref{tab:evidence_reassessment} compares
dependency-aware updates with state retention,
full recomputation, and external baselines.
FusionArbiter reduces stale-record reuse from
30.00\% to 2.50\% relative to state retention,
and re-executed operations from 8.00 to 2.85
relative to full recomputation.
It also achieves lower stale-reuse rates than
ReAct and Earth-Agent.
However, the remaining 2.50\% stale-reuse and
incorrect-invalidation rates indicate that
reassessment does not fully match the reference.

\noindent\textbf{Evidence-grounded reasoning traces:}
Figure~\ref{fig:evidence_grounded_reasoning} illustrates how the verified evidence
state guides experimental decisions.
Case A resolves missing source evidence before
execution, whereas Case B invalidates a
dependent evaluation after a metric-implementation
change while retaining the unaffected checkpoint.
These examples complement the quantitative
results by illustrating evidence-grounded
action selection and selective reassessment.

\subsection{RR-Constrained FR Checkpoint Selection}
\label{sec:exp_checkpoint_selection}

\noindent\textbf{Criterion-dependent checkpoint selection:}
Figure~\ref{fig:rr_constrained_checkpoint_selection} illustrates four representative
relationships among RR-best, FR-best, and
RR-constrained FR selections. In Figure~\ref{fig:rr_constrained_checkpoint_selection}(a),
the unconstrained FR-best checkpoint fails
RR qualification, whereas the remaining
cases demonstrate that the constrained
selection can coincide with either RR-best
or FR-best. These observations illustrate
how RR qualification affects FR-oriented
checkpoint preference.

\noindent\textbf{Qualitative comparison:}
Figure~\ref{fig5} further compares the FR fusion outputs of different UCLN checkpoints. The spatially matched input regions and corresponding fusion outputs enable a direct visual examination of checkpoint-dependent differences under the same observation setting.

\subsection{Fusion Across Sensor Configurations}

\noindent\textbf{Cross-sensor RR evaluation:}
The four-band evaluation reveals substantial
sensor-dependent variation in model preferences.
RAMSF achieves the highest Q2n in five of the six
cross-sensor directions, whereas the in-domain
leaders differ across GF2, QB, and SV1.
For eight-band cross-satellite transfer,
the Q2n leader changes from SSUN-Net on WV3
(0.9105) to PreMix on WV2 (0.8550),
accompanied by a reorganization of model rankings
across evaluation metrics.

\noindent\textbf{FR and hyperspectral evaluation:}
Table~\ref{tab:ose1-18band} reports RR and FR
performance on OSE1. PreMix achieves the best
RR results in ERGAS, SAM,
and Q2n, whereas FusionNet achieves
the highest QNR and the lowest
spatial distortion. RAMSF obtains
the lowest spectral distortion and
the second-highest QNR.
These results highlight metric-dependent
model preferences across RR and FR protocols.

\subsection{Runtime Cost and Numerical Integrity}

Caching reduces median controller latency from
160.47 to 12.38 ms (P95: 221.83 to 18.72 ms),
with negligible change in peak memory.
Median latency is thus reduced by approximately 92.3
Under matched inputs, checkpoints, preprocessing,
and evaluation settings, all 48 paired evaluations
across 24 configurations show zero reported
differences in fused outputs and quality metrics.
These results demonstrate efficient cached reasoning
and numerical consistency without altering the
underlying fusion computations.
More experiments are provided in the \textit{Supplementary Materials}.

\section{Conclusion}
\label{conclusion}

Successful execution and high reconstruction quality do not by themselves establish the validity of experimental conclusions. Our results show that model preferences vary with sensor configurations and evaluation criteria, making the scope of each comparison essential to its interpretation. FusionArbiter makes experimental requirements explicit, traceable, and verifiable, and reassesses affected decisions and results as their supporting evidence changes. Experiments demonstrate improved verified workflow completion and numerical consistency under matched execution settings. Residual reassessment errors highlight the need to improve evidence binding and dependency tracking. FusionArbiter advances RSIF experimentation beyond performance measurement toward scientific conclusions grounded in traceable and verifiable evidence. 

\section*{LLM Usage Statement}
The research motivation and methodology were developed without AI assistance, and all experimental imagery originated from real satellite observations. During manuscript preparation, ChatGPT (OpenAI) was used to check grammar and polish the English of selected sentences. Claude (Anthropic) and DeepSeek were used to obtain reviewer-style feedback. Most of this feedback fell outside the scope of the study, and only corrections to typographical errors were adopted. Accordingly, AI tools were used only at the “Assist” level. The authors take full responsibility for the research design, methodology, data, experimental results, references, and conclusions.







\bibliographystyle{IEEEtran}
\bibliography{Reference}

@ARTICLE{4305344,
  author={Aiazzi, Bruno and Baronti, Stefano and Selva, Massimo},
  journal={IEEE Trans. Geosci. Remote Sens.}, 
  title={Improving Component Substitution Pansharpening Through Multivariate Regression of MS $+$Pan Data}, 
  year={2007},
  volume={45},
  number={10},
  pages={3230-3239},
  doi={10.1109/TGRS.2007.901007}}

@ARTICLE{6998089,
  author={Vivone, Gemine and Alparone, Luciano and Chanussot, Jocelyn and Dalla Mura, Mauro and Garzelli, Andrea and Licciardi, Giorgio A. and Restaino, Rocco and Wald, Lucien},
  journal={IEEE Trans. Geosci. Remote Sens.}, 
  title={A Critical Comparison Among Pansharpening Algorithms}, 
  year={2015},
  volume={53},
  number={5},
  pages={2565-2586},
  doi={10.1109/TGRS.2014.2361734}}

@article{DURAN201778,
title = {A survey of pansharpening methods with a new band-decoupled variational model},
journal = {ISPRS J. Photogramm. Remote Sens.},
volume = {125},
pages = {78-105},
year = {2017},
issn = {0924-2716},
doi = {10.1016/j.isprsjprs.2016.12.013},
author = {J. Duran and A. Buades and B. Coll and C. Sbert and G. Blanchet}
}

@ARTICLE{9240949,
  author={Deng, Liang-Jian and Vivone, Gemine and Jin, Cheng and Chanussot, Jocelyn},
  journal={IEEE Trans. Geosci. Remote Sens.}, 
  title={Detail Injection-Based Deep Convolutional Neural Networks for Pansharpening}, 
  year={2021},
  volume={59},
  number={8},
  pages={6995-7010},
  doi={10.1109/TGRS.2020.3031366}}

@inproceedings{mucnn,
  author    = {Wang, Yudong and Deng, Liang-Jian and Zhang, Tian-Jing and Wu, Xiao},
  title     = {{SSconv}: Explicit Spectral-to-Spatial Convolution for Pansharpening},
  booktitle = {Proc. 29th ACM Int. Conf. Multimedia (ACM MM)},
  series    = {MM '21},
  year      = {2021},
  pages     = {4472--4480},
  publisher = {Association for Computing Machinery},
  address   = {New York, NY, USA},
  location  = {Virtual Event, China},
  isbn      = {9781450386517},
  doi       = {10.1145/3474085.3475600}
}

@InProceedings{Bandara_2022_CVPR,
    author    = {Bandara, Wele Gedara Chaminda and Patel, Vishal M.},
    title     = {HyperTransformer: A Textural and Spectral Feature Fusion Transformer for Pansharpening},
    booktitle = {Proc. IEEE/CVF Conf. Comput. Vis. Pattern Recognit. (CVPR)},
    month     = {June},
    year      = {2022},
    pages     = {1767-1777}
}

@article{Peng_2024,
   title={FusionMamba: Efficient Remote Sensing Image Fusion With State Space Model},
   volume={62},
   ISSN={1558-0644},
   DOI={10.1109/tgrs.2024.3496073},
   journal={IEEE Trans. Geosci. Remote Sens.},
   publisher={Institute of Electrical and Electronics Engineers (IEEE)},
   author={Peng, Siran and Zhu, Xiangyu and Deng, Haoyu and Deng, Liang-Jian and Lei, Zhen},
   year={2024},
   pages={1–16} }

@INPROCEEDINGS{9578619,
  author={Xu, Shuang and Zhang, Jiangshe and Zhao, Zixiang and Sun, Kai and Liu, Junmin and Zhang, Chunxia},
  booktitle={Proc. IEEE/CVF Conf. Comput. Vis. Pattern Recognit. (CVPR)}, 
  title={Deep Gradient Projection Networks for Pan-sharpening}, 
  year={2021},
  volume={},
  number={},
  pages={1366-1375},
  doi={10.1109/CVPR46437.2021.00142}}

@ARTICLE{10034991,
  author={Lu, Hangyuan and Yang, Yong and Huang, Shuying and Chen, Xiaolong and Chi, Biwei and Liu, Aizhu and Tu, Wei},
  journal={IEEE Trans. Geosci. Remote Sens.}, 
  title={AWFLN: An Adaptive Weighted Feature Learning Network for Pansharpening}, 
  year={2023},
  volume={61},
  number={},
  pages={1-15},
  doi={10.1109/TGRS.2023.3241643}}

@article{CUI202522,
title = {Pansharpening via predictive filtering with element-wise feature mixing},
journal = {ISPRS J. Photogramm. Remote Sens.},
volume = {219},
pages = {22-37},
year = {2025},
issn = {0924-2716},
doi = {10.1016/j.isprsjprs.2024.10.029},
author = {Yongchuan Cui and Peng Liu and Yan Ma and Lajiao Chen and Mengzhen Xu and Xingyan Guo}
}

@inproceedings{SSUNNet2025,
  author    = {Shijie Fang and Hongping Gan},
  title     = {SSUN-Net: Spatial-Spectral Prior-Aware Unfolding Network for Pan-Sharpening},
  booktitle = {Proc. AAAI Conf. Artif. Intell.},
  volume    = {39},
  number    = {3},
  pages     = {2897–2905},
  year      = {2025},
  doi       = {10.1609/aaai.v39i3.32296}
}

@article{liu2026ucln,
  title={Interpretable pan-sharpening via explicit spatial-spectral closed-loop priors},
  author={Liu, Chuang and Zhang, Zhiqi and Ye, Zhiwei and Wu, Xiao and Wang, Mi and Guo, Jianhua},
  journal={Pattern Recognition},
  volume={180},
  pages={114301},
  year={2026},
  doi={10.1016/j.patcog.2026.114301},
}

@inproceedings{li2023local,
title={Local-Global Transformer Enhanced Unfolding Network for Pan-sharpening},
author={Li, Mingsong and Liu, Yikun and Xiao, Tao and Huang, Yuwen and Yang, Gongping},
booktitle = {Proc. Int. Joint Conf. Artif. Intell. (IJCAI)},
pages={1071--1079},
numpages = {9},
articleno = {119},
year = {2023},
}

@ARTICLE{10706703,
  author={Zhou, Man and Zheng, Naishan and He, Xuanhua and Hong, Danfeng and Chanussot, Jocelyn},
  journal={IEEE Trans. Pattern Anal. Mach. Intell.}, 
  title={Probing Synergistic High-Order Interaction for Multi-Modal Image Fusion}, 
  year={2025},
  volume={47},
  number={2},
  pages={840-857},
  doi={10.1109/TPAMI.2024.3475485}}

@ARTICLE{5159503,
  author={Garzelli, Andrea and Nencini, Filippo},
  journal={IEEE Geosci. Remote Sens. Lett.}, 
  title={Hypercomplex Quality Assessment of Multi/Hyperspectral Images}, 
  year={2009},
  volume={6},
  number={4},
  pages={662-665},
  doi={10.1109/LGRS.2009.2022650}}

@ARTICLE{10934049,
  author={Liu, Chuang and Zhang, Zhiqi and Wang, Mi},
  journal={IEEE Trans. Geosci. Remote Sens.}, 
  title={RAMSF: A Novel Generic Framework for Optical Remote Sensing Multimodal Spatial-Spectral Fusion}, 
  year={2025},
  volume={63},
  number={},
  pages={1-22},
  doi={10.1109/TGRS.2025.3552937}}

@ARTICLE{9841513,
  author={Hu, Jin-Fan and Huang, Ting-Zhu and Deng, Liang-Jian and Dou, Hong-Xia and Hong, Danfeng and Vivone, Gemine},
  journal={IEEE Geosci. Remote Sens. Lett.}, 
  title={Fusformer: A Transformer-Based Fusion Network for Hyperspectral Image Super-Resolution}, 
  year={2022},
  volume={19},
  number={},
  pages={1-5},
  doi={10.1109/LGRS.2022.3194257}}

@article{ZHENG2022108717,
title = {HFA-Net: High frequency attention siamese network for building change detection in VHR remote sensing images},
journal = {Pattern Recognit.},
volume = {129},
pages = {108717},
year = {2022},
issn = {0031-3203},
doi = {10.1016/j.patcog.2022.108717},
author = {Hanhong Zheng and Maoguo Gong and Tongfei Liu and Fenlong Jiang and Tao Zhan and Di Lu and Mingyang Zhang},
}

@INPROCEEDINGS{10656870,
  author={Yi, Xunpeng and Xu, Han and Zhang, Hao and Tang, Linfeng and Ma, Jiayi},
  booktitle={Proc. IEEE/CVF Conf. Comput. Vis. Pattern Recognit. (CVPR)}, 
  title={Text-IF: Leveraging Semantic Text Guidance for Degradation-Aware and Interactive Image Fusion}, 
  year={2024},
  volume={},
  number={},
  pages={27016-27025},
  doi={10.1109/CVPR52733.2024.02552}}

@article{TANG202228,
title = {Image fusion in the loop of high-level vision tasks: A semantic-aware real-time infrared and visible image fusion network},
journal = {Inf. Fusion},
volume = {82},
pages = {28-42},
year = {2022},
issn = {1566-2535},
doi = {10.1016/j.inffus.2021.12.004},
author = {Linfeng Tang and Jiteng Yuan and Jiayi Ma},
}

@ARTICLE{7000523,
  author={Simões, Miguel and Bioucas‐Dias, José and Almeida, Luis B. and Chanussot, Jocelyn},
  journal={IEEE Trans. Geosci. Remote Sens.}, 
  title={A Convex Formulation for Hyperspectral Image Superresolution via Subspace-Based Regularization}, 
  year={2015},
  volume={53},
  number={6},
  pages={3373-3388},
  doi={10.1109/TGRS.2014.2375320}}

@article{vivone2021benchmark,
  author = {Vivone, Gemine and Dalla Mura, Mauro and Garzelli, Andrea and Restaino, Rocco and Scarpa, Giuseppe and Ulfarsson, Magnus O. and Alparone, Luciano and Chanussot, Jocelyn},
  title = {A New Benchmark Based on Recent Advances in Multispectral Pansharpening: Revisiting Pansharpening with Classical and Emerging Pansharpening Methods},
  journal = {IEEE Geosci. Remote Sens. Mag.},
  year = {2021},
  volume = {9},
  number = {1},
  pages = {53--81},
  doi = {10.1109/MGRS.2020.3019315}
}

@article{deng2022benchmark,
  author = {Deng, Liang-Jian and Vivone, Gemine and Paoletti, Mercedes E. and Scarpa, Giuseppe and He, Jiang and Zhang, Yongjun and Chanussot, Jocelyn and Plaza, Antonio},
  title = {Machine Learning in Pansharpening: A Benchmark, From Shallow to Deep Networks},
  journal = {IEEE Geosci. Remote Sens. Mag.},
  year = {2022},
  volume = {10},
  number = {3},
  pages = {279--315},
  doi = {10.1109/MGRS.2022.3187652}
}

@inproceedings{yao2023react,
  author = {Yao, Shunyu and Zhao, Jeffrey and Yu, Dian and Du, Nan and Shafran, Izhak and Narasimhan, Karthik and Cao, Yuan},
  title = {{ReAct}: Synergizing Reasoning and Acting in Language Models},
  booktitle = {International Conference on Learning Representations},
  year = {2023},
  url = {https://arxiv.org/abs/2210.03629}
}

@inproceedings{huang2023mlagentbench,
  author = {Huang, Qian and Vora, Jian and Liang, Percy and Leskovec, Jure},
  title = {{MLAgentBench}: Evaluating Language Agents on Machine Learning Experimentation},
  booktitle = {Proceedings of the 41st International Conference on Machine Learning},
  series = {Proceedings of Machine Learning Research},
  volume = {235},
  pages = {20271--20309},
  year = {2024},
  publisher = {PMLR},
  url = {https://proceedings.mlr.press/v235/huang24y.html}
}

@article{yamada2025aiscientistv2,
  author = {Yamada, Yutaro and Lange, Robert Tjarko and Lu, Cong and Hu, Shengran and Lu, Chris and Foerster, Jakob and Clune, Jeff and Ha, David},
  title = {The {AI Scientist-v2}: Workshop-Level Automated Scientific Discovery via Agentic Tree Search},
  journal = {arXiv preprint arXiv:2504.08066},
  year = {2025},
  url = {https://arxiv.org/abs/2504.08066}
}

@inproceedings{feng2026earthagent,
  author = {Feng, Peilin and Lv, Zhutao and Ye, Junyan and Wang, Xiaolei and Huo, Xinjie and Yu, Jinhua and Xu, Wanghan and Zhang, Wenlong and Bai, Lei and He, Conghui and Li, Weijia},
  title = {{Earth-Agent}: Unlocking the Full Landscape of Earth Observation with Agents},
  booktitle = {International Conference on Learning Representations},
  year = {2026},
  url = {https://arxiv.org/abs/2509.23141}
}

@article{kang2026ringmoclaw,
  author = {Kang, Kaiyue and He, Qixuan and Wang, Peijin and Feng, Yingchao and Ren, Chao and Wang, Kangxin and Diao, Wenhui and Wang, Yixiao and Zhao, Liangjin and Wei, Kaiwen and Liu, Nayu and Sun, Xian},
  title = {{RingMoClaw}: An Experience-Inspired Multi-Agent Framework for Self-Evolving Research in Remote Sensing},
  journal = {IEEE Trans. Geosci. Remote Sens.},
  year = {2026},
  note = {Early access, September 16, 2026},
  doi = {10.1109/TGRS.2026.3734082},
  url = {https://arxiv.org/abs/2609.00814}
}

@article{zhao2026rsi4eo,
  author = {Zhao, Sijie and Zhou, Zeqi and Qi, Heli and Fu, Xuanchao and Zheng, Zhuo and Xia, Junshi and Wang, Junjue and Xuan, Weihao and Yokoya, Naoto},
  title = {The Last Remote Sensing Model Built by Humans? Casting Any Earth Observation Task as Recursive Self-Improvement},
  journal = {arXiv preprint arXiv:2610.18845},
  year = {2026},
  url = {https://arxiv.org/abs/2610.18845}
}

@inproceedings{mu2026hirsagent,
  author = {Mu, Boyang and Wei, Zhiwei and Peng, Mugen and Xu, Wenjia},
  title = {{HiRS-Agent}: A Hierarchical Multi-Agent System for Reliable Long-Horizon Remote Sensing Task Solving},
  booktitle = {Proceedings of the 34th ACM International Conference on Multimedia},
  year = {2026},
  note = {Accepted; public preprint arXiv:2608.30672},
  doi = {10.1145/3767308.3835311},
  url = {https://arxiv.org/abs/2608.30672}
}

@article{liu2026rsureagent,
  author = {Liu, Fuyuan and Liu, Nayu and Yu, Wenhao and Wang, Peijin and Feng, Yingchao and Yao, Fanglong and Wan, Liang and Feng, Wei},
  title = {{RSure-Agent}: Reliable Use of Tool Observations for Remote Sensing Agents},
  journal = {arXiv preprint arXiv:2610.04836},
  year = {2026},
  url = {https://arxiv.org/abs/2610.04836}
}

@article{8334206,
  author  = {Scarpa, Giuseppe and Vitale, Sergio and Cozzolino, Davide},
  title   = {Target-Adaptive {CNN}-Based Pansharpening},
  journal = {IEEE Trans. Geosci. Remote Sens.},
  year    = {2018},
  volume  = {56},
  number  = {9},
  pages   = {5443--5457},
  doi     = {10.1109/TGRS.2018.2817393}
}

@article{wald1997assessment,
  author  = {Wald, Lucien and Ranchin, Thierry and Mangolini, Marc},
  title   = {Fusion of Satellite Images of Different Spatial Resolutions: Assessing the Quality of Resulting Images},
  journal = {Photogramm. Eng. Remote Sens.},
  year    = {1997},
  volume  = {63},
  number  = {6},
  pages   = {691--699}
}

@article{alparone2008qnr,
  author  = {Alparone, Luciano and Aiazzi, Bruno and Baronti, Stefano and Garzelli, Andrea and Nencini, Filippo and Selva, Massimo},
  title   = {Multispectral and Panchromatic Data Fusion Assessment Without Reference},
  journal = {Photogramm. Eng. Remote Sens.},
  year    = {2008},
  volume  = {74},
  number  = {2},
  pages   = {193--200},
  doi     = {10.14358/PERS.74.2.193}
}

@inproceedings{aiazzi2014hqnr,
  author    = {Aiazzi, Bruno and Alparone, Luciano and Baronti, Stefano and Carl{\`a}, Roberto and Garzelli, Andrea and Santurri, Leonardo},
  title     = {Full Scale Assessment of Pansharpening Methods and Data Products},
  booktitle = {Image and Signal Processing for Remote Sensing XX},
  series    = {Proc. SPIE},
  year      = {2014},
  volume    = {9244},
  doi       = {10.1117/12.2067770}
}

@inproceedings{feng2020codebert,
  title     = {{CodeBERT}: A Pre-Trained Model for Programming and Natural Languages},
  author    = {Feng, Zhangyin and Guo, Daya and Tang, Duyu and Duan, Nan and Feng, Xiaocheng and Gong, Ming and Shou, Linjun and Qin, Bing and Liu, Ting and Jiang, Daxin and Zhou, Ming},
  booktitle = {Findings of the Association for Computational Linguistics: EMNLP 2020},
  pages     = {1536--1547},
  year      = {2020},
  publisher = {Association for Computational Linguistics},
  doi       = {10.18653/v1/2020.findings-emnlp.139}
}

@inproceedings{vaswani2017attention,
  title     = {Attention Is All You Need},
  author    = {Vaswani, Ashish and Shazeer, Noam and Parmar, Niki and Uszkoreit, Jakob and Jones, Llion and Gomez, Aidan N. and Kaiser, Lukasz and Polosukhin, Illia},
  booktitle = {Advances in Neural Information Processing Systems},
  volume    = {30},
  pages     = {5998--6008},
  year      = {2017}
}

@inproceedings{ying2021graphormer,
  title     = {Do Transformers Really Perform Badly for Graph Representation?},
  author    = {Ying, Chengxuan and Cai, Tianle and Luo, Shengjie and Zheng, Shuxin and Ke, Guolin and He, Di and Shen, Yanming and Liu, Tie-Yan},
  booktitle = {Advances in Neural Information Processing Systems},
  volume    = {34},
  year      = {2021}
}

@inproceedings{cho2014learning,
  title     = {Learning Phrase Representations using {RNN} Encoder--Decoder for Statistical Machine Translation},
  author    = {Cho, Kyunghyun and van Merri{\"e}nboer, Bart and Gulcehre, Caglar and Bahdanau, Dzmitry and Bougares, Fethi and Schwenk, Holger and Bengio, Yoshua},
  booktitle = {Proceedings of the 2014 Conference on Empirical Methods in Natural Language Processing (EMNLP)},
  pages     = {1724--1734},
  year      = {2014},
  publisher = {Association for Computational Linguistics},
  doi       = {10.3115/v1/D14-1179}
}

@inproceedings{vinyals2015pointer,
  title     = {Pointer Networks},
  author    = {Vinyals, Oriol and Fortunato, Meire and Jaitly, Navdeep},
  booktitle = {Advances in Neural Information Processing Systems},
  volume    = {28},
  pages     = {2692--2700},
  year      = {2015}
}

@ARTICLE{11774856,
  author={Liu, Chuang and Guo, Jianhua and Wu, Xiao and Zhang, Zhiqi and Wang, Mi},
  journal={IEEE Geoscience and Remote Sensing Magazine}, 
  title={Unified Hyperspectral Fusion in Earth Observation: An observation-conditioned semantic closed-loop framework}, 
  year={2026},
  volume={},
  number={},
  pages={2-30},
  doi={10.1109/MGRS.2026.3743303}}

@article{Yokoya2017Review,
  author  = {Yokoya, Naoto and Grohnfeldt, Claas and Chanussot, Jocelyn},
  title   = {Hyperspectral and Multispectral Data Fusion:
             A Comparative Review of the Recent Literature},
  journal = {IEEE Geoscience and Remote Sensing Magazine},
  year    = {2017},
  volume  = {5},
  number  = {2},
  pages   = {29--56},
  doi     = {10.1109/MGRS.2016.2637824}
}

@article{Dian2021Guidelines,
  author  = {Dian, Renwei and Li, Shutao and Sun, Bin and Guo, Anjing},
  title   = {Recent Advances and New Guidelines on
             Hyperspectral and Multispectral Image Fusion},
  journal = {Information Fusion},
  year    = {2021},
  volume  = {69},
  pages   = {40--51},
  doi     = {10.1016/j.inffus.2020.11.001}
}

@article{Yan2025Review,
  author  = {Yan, Hao-Fang and Zhao, Yong-Qiang and
             Chan, Jonathan Cheung-Wai and Kong, Seong G. and
             El-Bendary, Nashwa and Reda, Mohamed},
  title   = {Hyperspectral and Multispectral Image Fusion:
             When Model-Driven Meet Data-Driven Strategies},
  journal = {Information Fusion},
  year    = {2025},
  volume  = {116},
  pages   = {102803},
  doi     = {10.1016/j.inffus.2024.102803}
}

@inproceedings{Xie_2019_CVPR,
  author    = {Xie, Qi and Zhou, Minghao and Zhao, Qian and
               Meng, Deyu and Zuo, Wangmeng and Xu, Zongben},
  title     = {Multispectral and Hyperspectral Image Fusion
               by {MS/HS} Fusion Net},
  booktitle = {Proceedings of the IEEE/CVF Conference on
               Computer Vision and Pattern Recognition},
  year      = {2019},
  pages     = {1585--1594}
}

@inproceedings{Zhang_2020_CVPR,
  author    = {Zhang, Lei and Nie, Jiangtao and Wei, Wei and
               Zhang, Yanning and Liao, Shengcai and Shao, Ling},
  title     = {Unsupervised Adaptation Learning for
               Hyperspectral Imagery Super-Resolution},
  booktitle = {Proceedings of the IEEE/CVF Conference on
               Computer Vision and Pattern Recognition},
  year      = {2020},
  pages     = {3073--3082}
}

\end{document}